\documentclass[letterpaper]{article} 
\usepackage{aaai2027}  
\usepackage[hyphens]{url}  
\usepackage{graphicx} 
\usepackage{natbib}  
\usepackage{caption} 
\usepackage{algorithm}
\usepackage{algorithmic}
\usepackage{booktabs}
\usepackage{multirow}
\usepackage{graphicx}
\usepackage{array}
\usepackage{amsmath}
\usepackage{amssymb}
\usepackage{xcolor}
\usepackage{colortbl}

\definecolor{FullGray}{HTML}{F0F0F0}
\definecolor{RLTRBlue}{HTML}{E3EFFA}

\usepackage{newfloat}
\usepackage{listings}
\DeclareCaptionStyle{ruled}{labelfont=normalfont,labelsep=colon,strut=off} 
\floatstyle{ruled}
\newfloat{listing}{tb}{lst}{}
\floatname{listing}{Listing}

\usepackage{booktabs}

\title{Text-Residual Visual Token Pruning for Efficient Vision-Language Models via Reinforcement Learning}
\author{
Huawei Ji\textsuperscript{\rm 1}, Junran Zhang\textsuperscript{\rm 1}, Baixi Chen\textsuperscript{\rm 2}, Yuanhao Sun\textsuperscript{\rm 1},
Cheng Deng\textsuperscript{\rm 3}, \\Jiaxin Ding\textsuperscript{\rm 1}\corresponding, Luoyi Fu\textsuperscript{\rm 1}, Xinbing Wang\textsuperscript{\rm 1}
}
\affiliations{
\textsuperscript{\rm 1}Shanghai Jiao Tong University, Shanghai, China\\
\textsuperscript{\rm 2}Tongji University, Shanghai, China\\
\textsuperscript{\rm 3}University of Edinburgh, Edinburgh, United Kingdom\\
\{sjtu3365981, zjr2022, h\_iden, jiaxinding, yiluofu, xwang8\}@sjtu.edu.cn
}

\begin{document}

\maketitle

\begin{abstract}
Visual token pruning is an important approach to accelerating vision--language models (VLMs). Most existing training-free methods use fixed heuristics to estimate token importance, but their effectiveness varies substantially across architectures and compression budgets. To address these limitations, we propose \textbf{R}einforcement \textbf{L}earning for \textbf{T}oken \textbf{R}eduction (\textbf{RLTR}), which learns token selection directly from feedback provided by the frozen target VLM. This direct feedback allows the pruning policy to account for the characteristics of each VLM architecture. RLTR employs a text-residual pruner that models instruction-conditioned importance as a residual correction to a visual-only estimate, providing a stable optimization path and reducing the learning burden to capturing instruction-dependent importance shifts. To reduce sensitivity to compression budgets, RLTR samples token rankings from a Plackett--Luce policy via Gumbel perturbations and uses their prefixes to construct progressive trajectories from mild to aggressive pruning. The target VLM evaluates the intermediate selections, and rewards collected across stages jointly optimize the entire trajectory. Extensive experiments demonstrate that RLTR advances the empirical Pareto frontier on Qwen3-VL and achieves the most consistent performance--efficiency trade-off across compression budgets on LLaVA-1.5. 
\end{abstract}

\section{Introduction}

Vision--language models (VLMs) have achieved remarkable progress in visual question answering, OCR, and document understanding~\cite{hudson2019gqa,kim2022ocr,huang2022layoutlmv3}, including academic literature parsing~\cite{ji2025aceparse}. However, the large number of visual tokens substantially increases the language model's context length, leading to considerable computational and memory overhead. Prior work has shown that many of these tokens are redundant and contribute little to the final response~\cite{bolya2023token}. Visual token pruning therefore offers a promising way to improve inference efficiency while preserving model performance.

\begin{figure}[!t]
    \centering
    \includegraphics[width=\columnwidth]{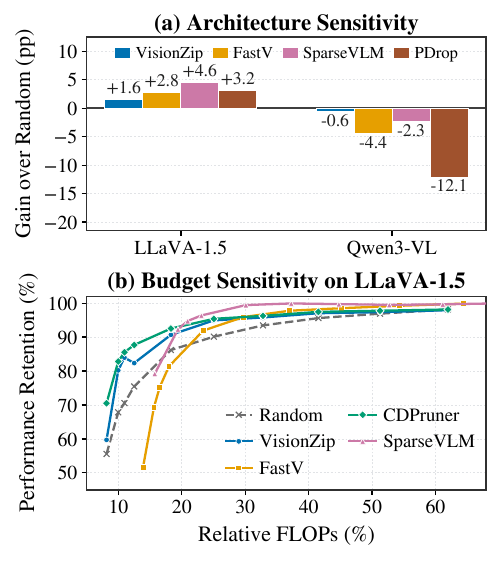}
    \caption{Architecture and budget sensitivity of training-free pruning.
    (a) Performance gains over Random at $40\%$ relative FLOPs.
    (b) Efficiency--performance curves on LLaVA-1.5.
    The relative advantages of different methods vary across architectures and computational budgets.}
    \label{fig:preliminary_exp}
    \vspace{-0.1cm}
\end{figure}

Existing training-free visual token pruning methods typically estimate token importance using heuristic signals derived from attention patterns or visual representations~\cite{chen2024image,yang2025topv}. Although easy to deploy, these proxies may not reflect each token's actual contribution to downstream generation, causing their effectiveness to vary across architectures and computational budgets. Figure~\ref{fig:preliminary_exp}(a) quantifies this architecture sensitivity by reporting performance gains over random token selection. The evaluated heuristics consistently improve over Random on LLaVA-1.5~\cite{li2024llava} but underperform Random on Qwen3-VL~\cite{yang2025qwen3}. Beyond architecture sensitivity, Figure~\ref{fig:preliminary_exp}(b) shows that heuristic rankings also vary across computational budgets. CDPruner~\cite{zhang2026beyond} is more competitive at lower budgets, whereas SparseVLM~\cite{zhang2024sparsevlm} performs better as the budget increases. Notably, FastV~\cite{chen2024image} degrades sharply under aggressive compression. This budget sensitivity makes heuristic results an incomplete reference for the empirical pruning frontier.

To overcome the limitations of heuristic signals, training-based methods learn token-retention policies from downstream supervision. Direct task feedback reduces reliance on hand-crafted proxies and aligns token selection with performance. However, pruner designs introduce optimization trade-offs. Some pruners jointly model visual and textual information, increasing expressiveness but enlarging the optimization space, demanding more data and potentially destabilizing policy learning~\cite{cao2026language,zeng2026glimpse}. Others select tokens using only visual features~\cite{zhu2025visionselector,wang2026top}. Although easier to optimize, such policies cannot capture instruction-dependent relevance. Beyond this trade-off, existing methods typically treat each compression budget as an independent target or conditioning variable, leaving token selections across budgets uncoupled and producing inconsistent rankings across retention ratios~\cite{ma2026contribution,huang2025dynamic}.

To address these limitations, we propose \textbf{RLTR}, short for \textbf{R}einforcement \textbf{L}earning for \textbf{T}oken \textbf{R}eduction. RLTR introduces a text-residual pruner that decomposes token importance into a visual base score and a text-conditioned residual. The visual pathway provides a stable ranking, while the residual branch adjusts it based on the instruction. When textual guidance is uninformative, the correction can approach zero. This design preserves instruction-dependent selection without learning a multimodal importance function from scratch, reducing the burden of policy optimization.

To improve consistency across compression budgets, RLTR organizes multiple retention ratios into a progressive trajectory from mild to aggressive pruning. It samples token rankings from a Plackett--Luce policy via Gumbel perturbations and uses their prefixes to construct nested selections across budgets. The frozen target VLM evaluates each selection using the gold-answer likelihood. Rewards collected across stages jointly optimize the shared ranking policy, explicitly coupling token selection across retention ratios. This formulation allows feedback from multiple budgets to shape a unified policy and provides a stronger reference for characterizing the empirical pruning frontier.

Extensive experiments show that RLTR advances the empirical Pareto frontier on Qwen3-VL. At \(10\%\) token retention, RLTR preserves \(88.4\%\) of full-model performance at \(65.7\%\) relative end-to-end FLOPs, outperforming the strongest baseline by \(0.7\) percentage points while using \(5.1\) points fewer FLOPs. At \(30\%\) retention, it achieves \(95.1\%\) performance retention, exceeding the strongest baseline by \(1.6\) points while using \(12.4\) points fewer FLOPs. On LLaVA-1.5, RLTR retains \(95.9\%\) and \(98.8\%\) of full-model performance at \(10\%\) and \(30\%\) token retention, respectively. Compared with the strongest lower-FLOPs baseline at each budget, RLTR improves performance retention by \(6.4\) and \(2.8\) percentage points, demonstrating consistent performance--efficiency gains across compression budgets.

Our contributions are threefold. (1) We introduce a text-residual pruner that refines a stable visual ranking with textual corrections, reducing the burden of multimodal policy optimization. (2) We formulate multi-budget pruning as progressive ranking trajectories, using Gumbel sampling and Plackett--Luce policy optimization to couple target-model feedback across retention ratios. (3) RLTR advances the empirical Pareto frontier on Qwen3-VL and achieves consistent performance--efficiency gains across budgets on LLaVA-1.5.

\section{Related Work}

\noindent\textbf{Training-Free Visual Token Compression.}
Training-free methods rank or merge tokens using attention, redundancy, similarity, or diversity. FastV, PyramidDrop, and SparseVLM~\cite{chen2024image,liang2026pyramid,zhang2024sparsevlm} use attention or visual redundancy, while LLaVA-PruMerge and VisionZip~\cite{shang2025llava,yang2025visionzip} combine importance-based selection with token merging. DivPrune promotes token diversity~\cite{alvar2025divprune}, and TopV considers spatial information~\cite{yang2025topv}. FitPrune and HiPrune~\cite{ye2025fit,liu2026hiprune} refine selection; HAP~\cite{sun2026hap} weights attention heads by cross-modal alignment. Although easy to deploy, these heuristics only approximate token contribution to the response. Performance is therefore sensitive to model architecture, hyperparameters, and budget, so no single heuristic consistently dominates the efficiency--performance frontier.

\noindent\textbf{Training-Based Visual Token Pruning.}
Training-based methods learn token-retention policies from downstream supervision. Dynamic-LLaVA~\cite{huang2025dynamic} learns vision--language sparsification through supervised training, while CaCoVID and MARC~\cite{ma2026contribution,wu2025marc} optimize video-token selection using reinforcement learning. VisionSelector and TOP-RL~\cite{zhu2025visionselector,wang2026top} learn selection from visual features, whereas TPRL and GlimpsePrune~\cite{cao2026language,zeng2026glimpse} jointly model visual and textual information. GRIP-VLM~\cite{huang2026grip} introduces budget conditioning and group-relative policy optimization. VisPCO~\cite{ji2026vispco} optimizes pruning configurations along a budget-aware Pareto frontier. Configuration search complements learning token rankings; RLTR couples nested selections across budgets through shared trajectory feedback, combining a text-residual pruner with a progressive multi-budget trajectory.

\section{Methodology}

\begin{figure*}[!t]
    \centering
    \includegraphics[width=\textwidth]{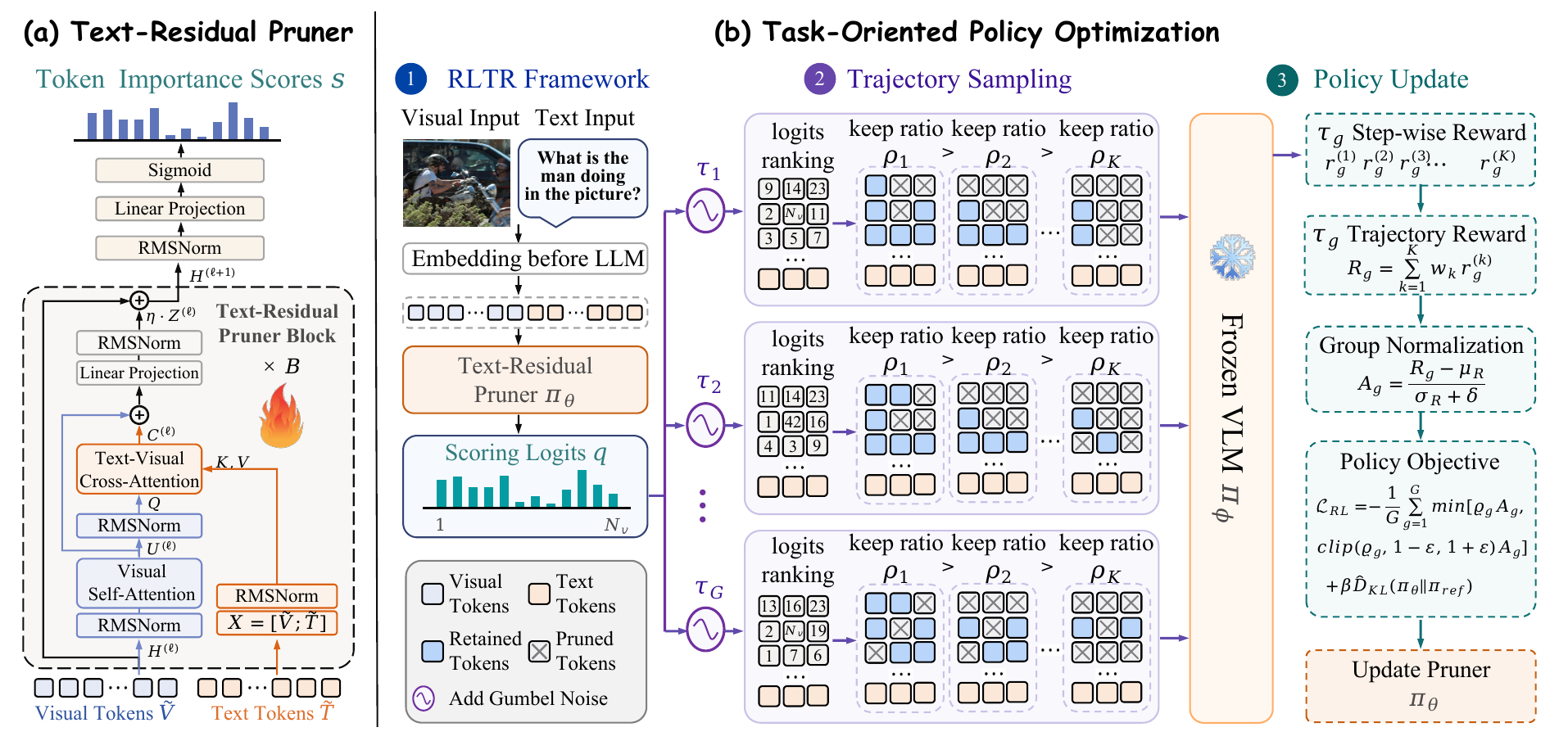}
    \caption{
    Overview of RLTR.
    (a) The text-residual pruner predicts instruction-aware token importance through residual corrections.
    (b) Gumbel perturbations sample \(G\) token rankings, whose prefixes form nested masks across budgets.
    Frozen VLM evaluates each stage using gold-answer likelihood.
    Rewards are aggregated and group-normalized to optimize the shared ranking through a clipped Plackett--Luce objective with reference-policy KL regularization.
    See the main text for detailed formulations.
    }
    \label{fig:framework}
    \vspace{-0.1cm}
\end{figure*}

\subsection{Text-Residual Pruner}

We introduce a text-residual pruner, illustrated in Figure~\ref{fig:framework}(a), to learn instruction-conditioned visual token importance for downstream generation. Textual instructions help identify visual evidence relevant to the task. However, learning token scores from joint vision--language representations enlarges the optimization space. Inspired by residual learning~\cite{he2016deep}, we instead introduce textual guidance as an incremental correction to a vision-based pathway.

Let the multimodal representation be
\begin{equation}
X=[\tilde T;\tilde V],
\end{equation}
where \(\tilde T\in\mathbb{R}^{N_t\times d}\) and \(\tilde V\in\mathbb{R}^{N_v\times d}\) denote the position-encoded textual and visual representations before entering the LLM. Since importance scores are predicted only for visual tokens, we initialize the visual pathway as
\begin{equation}
H^{(0)}=\tilde V.
\end{equation}

At the \(\ell\)-th pruner block, where \(\ell=0,\ldots,B-1\), visual self-attention first captures interactions among visual tokens:
\begin{equation}
U^{(\ell)}
=
\operatorname{SelfAttn}
\left(
\operatorname{RMSNorm}(H^{(\ell)})
\right).
\end{equation}
The resulting representations then attend to the multimodal sequence:
\begin{equation}
C^{(\ell)}
=
\operatorname{CrossAttn}
\left(
\operatorname{RMSNorm}(U^{(\ell)}),
\operatorname{RMSNorm}(X)
\right).
\end{equation}
Here, \(U^{(\ell)}\) provides the queries, while \(X\) provides the keys and values. The visual and cross-modal representations are combined to update the visual pathway:
\begin{align}
Z^{(\ell)}
&=
\operatorname{RMSNorm}
\left(\operatorname{Linear}(U^{(\ell)}+C^{(\ell)})\right), \\
&H^{(\ell+1)}
=
H^{(\ell)}+\eta Z^{(\ell)},
\label{eq:text_residual_update}
\end{align}
where \(H^{(\ell)},U^{(\ell)},C^{(\ell)},Z^{(\ell)}\in\mathbb{R}^{N_v\times d}\). RMSNorm stabilizes the feature scales during attention and fusion, while \(\eta\) is a fixed factor that controls the residual magnitude. After \(B\) blocks, the pre-sigmoid logits \(q\in\mathbb{R}^{N_v}\) and importance scores \(s\in(0,1)^{N_v}\) are
\begin{equation}
q=H^{(B)}w_s+b_s,
\qquad
s=\sigma(q),
\end{equation}
where \(w_s\) and \(b_s\) are learnable projection parameters. Unrolling the residual updates gives
\begin{equation}
H^{(B)}
=
\tilde V+\eta\sum_{\ell=0}^{B-1}Z^{(\ell)}.
\end{equation}
The scoring logits can therefore be written as
\begin{equation}
q
=
\underbrace{\tilde Vw_s+b_s}_{q_v(\tilde V)}
+
\underbrace{\eta\sum_{\ell=0}^{B-1}Z^{(\ell)}w_s}
_{\Delta q_{\theta}(\tilde V,\tilde T)}.
\label{eq:text_residual_parameterization}
\end{equation}
This is a functional decomposition induced by the residual parameterization rather than a partition into disjoint parameter sets. The first term provides a direct visual ranking, while the second captures instruction-conditioned corrections introduced through cross-attention. When textual guidance is uninformative, the correction can remain small, allowing the pruner to rely primarily on its visual pathway.

\begin{figure*}[!t]
    \centering
    \includegraphics[width=\textwidth]{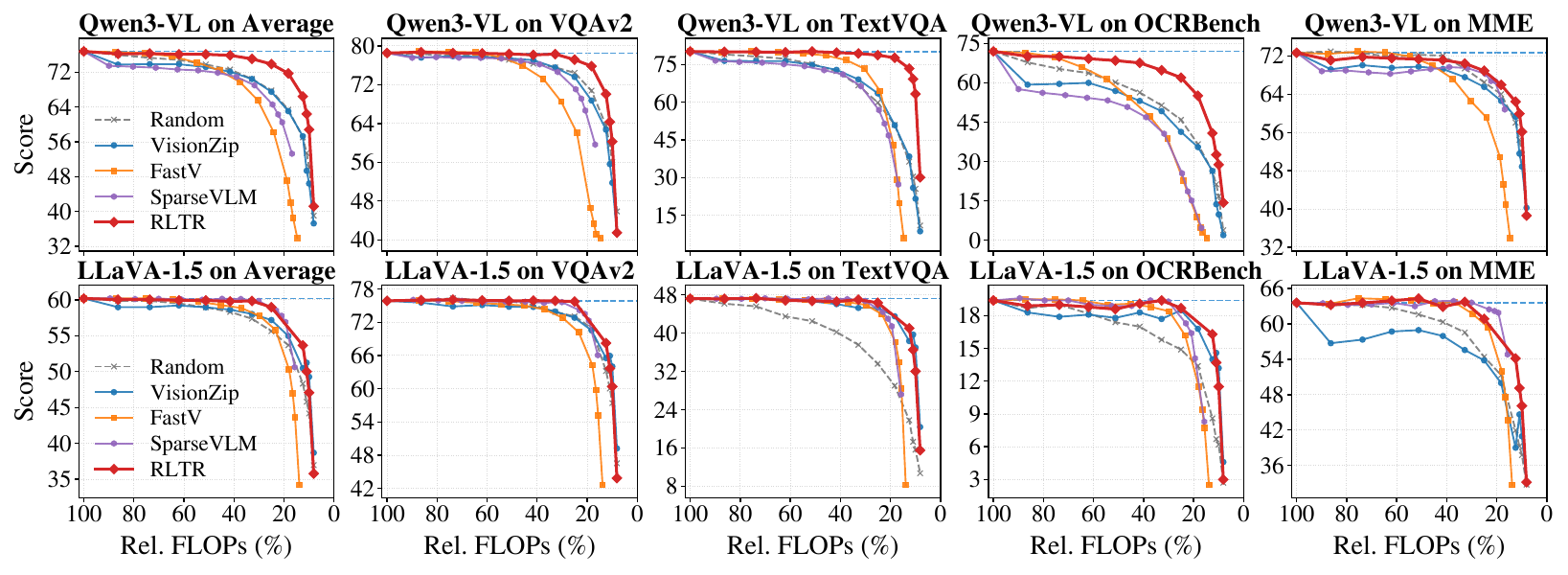}
    \caption{Per-benchmark computation--performance trade-offs on Qwen3-VL (top) and LLaVA-1.5 (bottom). The first column shows the normalized average, followed by four representative benchmarks. Each point corresponds to a token keep ratio, and the dashed line marks the unpruned baseline. The FLOPs axis is reversed, with more aggressive compression toward the right.}
    \label{fig:main_pareto}
    \vspace{-0.1cm}
\end{figure*}

\subsection{Task-Oriented Policy Optimization}

After obtaining logits, we optimize the pruner with task-level feedback from the frozen target VLM. Rather than optimizing retention ratios independently, RLTR represents multi-budget pruning as a trajectory from mild to aggressive compression. Each trajectory samples a token ranking and uses its prefixes to construct nested selections across budgets. Feedback along the trajectory jointly optimizes the ranking across retention ratios. Figure~\ref{fig:framework}(b) illustrates the pipeline.

\noindent\textbf{Gumbel-Based Progressive Trajectory.}
Let \(q\in\mathbb{R}^{N_v}\) denote the importance logits produced by the pruner. We consider a decreasing sequence of retention ratios
\begin{equation}
1\geq\rho_1>\rho_2>\cdots>\rho_K>0,
\end{equation}
where smaller ratios indicate more aggressive compression. To explore alternative token rankings, we independently perturb the logits for each trajectory:
\begin{equation}
\hat q_i^{(g)}
=
q_i+\lambda\epsilon_i^{(g)},
\qquad
\epsilon_i^{(g)}
\sim\operatorname{Gumbel}(0,1),
\end{equation}
where \(\lambda\) controls exploration and \(g\in\{1,\ldots,G\}\) indexes the sampled trajectories.

At stage \(k\), the mask is constructed from the corresponding prefix of the sampled ranking:
\begin{equation}
m_g^{(k)}
=
\operatorname{TopKMask}
\left(
\hat q^{(g)},\lfloor\rho_kN_v\rfloor
\right).
\end{equation}
Because all stages share the same ranking, the retained token sets are nested:
\begin{equation}
\mathcal{V}_g^{(1)}
\supset
\mathcal{V}_g^{(2)}
\supset\cdots\supset
\mathcal{V}_g^{(K)}.
\end{equation}
The resulting trajectory is
\begin{equation}
\tau_g
=
\left(
m_g^{(1)},m_g^{(2)},\ldots,m_g^{(K)}
\right).
\end{equation}
Each input produces \(G\) trajectories that explore different rankings while coupling selections across budgets.

\noindent\textbf{Ordered-Prefix Likelihood.}
Adding i.i.d.\ Gumbel noise and sorting the perturbed logits induces a Plackett--Luce distribution over token rankings~\cite{kool2019stochastic}. Let
\(\mathbf{a}_g=(i_1,\ldots,i_M)\) denote the ordered prefix sampled for trajectory \(g\), where \(M=\lfloor\rho_1N_v\rfloor\) is the largest number of retained tokens. Its probability is
\begin{equation}
\pi_\theta(\mathbf{a}_g\mid I,T)
=
\prod_{j=1}^{M}
\frac{
\exp\left(q_{i_j}/\lambda\right)
}{
\displaystyle
\sum_{i\notin\{i_1,\ldots,i_{j-1}\}}
\exp\left(q_i/\lambda\right)
}.
\label{eq:plackett_luce}
\end{equation}
The ordered prefix deterministically induces the nested mask trajectory
\(\tau_g=f(\mathbf{a}_g)\). Although multiple ordered prefixes may induce the same mask-only trajectory, policy optimization operates on the sampled action \(\mathbf{a}_g\), with its reward evaluated on \(f(\mathbf{a}_g)\). We therefore use
\(\pi_\theta(\mathbf{a}_g\mid I,T)\) as the policy likelihood. This shared-prefix formulation avoids separately modeling \(K\) dependent masks and couples feedback across budgets through a single ranking policy.

\begin{table*}[!t]
\centering
\footnotesize
\setlength{\tabcolsep}{3.5pt}
\renewcommand{\arraystretch}{0.92}
\resizebox{\textwidth}{!}{
\begin{tabular}{lcc|cc|cc|cc|cc|cc}
\toprule
\multirow{2}{*}{Method} &
\multirow{2}{*}{Keep} &
\multirow{2}{*}{Rel. FLOPs} &
\multicolumn{2}{c|}{VQA} &
\multicolumn{2}{c|}{Text/OCR} &
\multicolumn{2}{c|}{Perception} &
\multicolumn{2}{c|}{Reasoning} &
\multicolumn{2}{c}{Avg.} \\[-2pt]

\cmidrule(lr){4-5}
\cmidrule(lr){6-7}
\cmidrule(lr){8-9}
\cmidrule(lr){10-11}
\cmidrule(lr){12-13}

& & &
VQAv2 & GQA &
TextVQA & OCRB &
POPE & SEED &
SQA & MME &
Score & Ret. \\

\specialrule{\lightrulewidth}{\aboverulesep}{0pt}

Qwen3-VL Full
& 100\% & 100.0\%
& 78.5 & 59.3
& 80.2 & 72.0
& 87.9 & 76.2
& 87.3 & 72.7
& 76.8 & 100.0 \\

\specialrule{\lightrulewidth}{0pt}{\belowrulesep}

VisionZip~\cite{yang2025visionzip}
& 10\% & \textbf{62.5\%}
& 62.7 & 48.3
& 38.4 & 26.4
& 78.2 & 68.5
& 76.5 & 59.3
& 57.3 & 74.6 \\

FastV~\cite{chen2024image}
& 10\% & 65.2\%
& 46.6 & 38.3
& 43.0 & 8.9
& 65.4 & 52.4
& 71.0 & 50.8
& 47.1 & 61.3 \\

PDrop~\cite{liang2026pyramid}
& 10\% & 80.0\%
& 72.2 & 52.4
& 65.8 & 38.3
& 86.0 & 71.5
& 82.2 & 67.2
& 66.9 & 87.2 \\

SparseVLM~\cite{zhang2024sparsevlm}
& 10\% & 70.1\%
& 71.1 & \textbf{53.4}
& 56.9 & 25.5
& 86.7 & \textbf{73.0}
& 81.7 & \textbf{68.3}
& 64.6 & 84.1 \\

VisionSelector~\cite{zhu2025visionselector}
& 10\% & 68.9\%
& 68.8 & 52.7
& 55.6 & 34.2
& 85.3 & 72.6
& 81.2 & 66.1
& 64.6 & 84.1 \\

GlimpsePrune~\cite{zeng2026glimpse}
& 10\% & 70.8\%
& 72.4 & 53.3
& 66.3 & 37.9
& \textbf{86.8} & 72.5
& 82.4 & 66.9
& 67.3 & 87.7 \\

RLTR (Ours)
& 10\% & 65.7\%
& \textbf{74.2} & 52.1
& \textbf{70.3} & \textbf{45.1}
& 83.6 & 69.6
& \textbf{84.3} & 63.6
& \textbf{67.8} & \textbf{88.4} \\

\specialrule{\lightrulewidth}{0pt}{\belowrulesep}

VisionZip~\cite{yang2025visionzip}
& 30\% & \textbf{70.4\%}
& 73.6 & 55.1
& 63.5 & 41.3
& 86.3 & 73.9
& 80.7 & 65.5
& 67.5 & 87.9 \\

FastV~\cite{chen2024image}
& 30\% & 72.5\%
& 68.5 & 51.0
& 73.3 & 38.7
& 82.5 & 66.9
& 80.5 & 62.6
& 65.5 & 85.3 \\

PDrop~\cite{liang2026pyramid}
& 30\% & 86.0\%
& 75.6 & 56.8
& 74.1 & 52.4
& \textbf{88.3} & 73.6
& 84.0 & 69.4
& 71.8 & 93.5 \\

SparseVLM~\cite{zhang2024sparsevlm}
& 30\% & 77.7\%
& 76.2 & 56.8
& 71.1 & 46.9
& 88.1 & 74.1
& 84.4 & \textbf{69.7}
& 70.9 & 92.4 \\

VisionSelector~\cite{zhu2025visionselector}
& 30\% & 72.3\%
& 76.2 & 55.8
& 71.4 & 47.5
& 87.4 & 73.5
& 83.7 & 68.9
& 70.5 & 91.9 \\

GlimpsePrune~\cite{zeng2026glimpse}
& 30\% & 78.2\%
& 76.0 & 56.5
& 70.9 & 48.2
& 88.1 & \textbf{74.9}
& 84.5 & 69.5
& 71.1 & 92.6 \\

RLTR (Ours)
& 30\% & 73.6\%
& \textbf{77.3} & \textbf{57.9}
& \textbf{75.2} & \textbf{56.5}
& 88.0 & 74.4
& \textbf{85.0} & 69.6
& \textbf{73.0} & \textbf{95.1} \\

\midrule

LLaVA-1.5 Full
& 100\% & 100.0\%
& 75.9 & 60.5
& 47.2 & 19.4
& 83.8 & 65.2
& 66.0 & 63.6
& 60.2 & 100.0 \\

\specialrule{\lightrulewidth}{0pt}{\belowrulesep}

VisionZip~\cite{yang2025visionzip}
& 10\% & \textbf{30.0\%}
& 65.5 & 51.2
& 38.4 & 14.0
& 75.9 & 54.6
& 65.2 & 39.0
& 50.5 & 83.8 \\

FastV~\cite{chen2024image}
& 10\% & 34.7\%
& 64.3 & 50.4
& 38.1 & 11.5
& 67.5 & 52.7
& 65.9 & 51.9
& 50.3 & 83.5 \\

CDPruner~\cite{zhang2026beyond}
& 10\% & 30.5\%
& 70.6 & 55.1
& 38.6 & 14.7
& 80.6 & 59.8
& 66.3 & 45.5
& 53.9 & 89.5 \\

SparseVLM~\cite{zhang2024sparsevlm}
& 10\% & 40.7\%
& 74.2 & \textbf{58.8}
& 44.5 & 17.3
& \textbf{81.6} & \textbf{63.5}
& 65.9 & \textbf{62.5}
& \textbf{58.5} & \textbf{97.2} \\

VisionSelector~\cite{zhu2025visionselector}
& 10\% & 35.6\%
& 67.9 & 54.3
& 40.2 & 16.6
& 78.2 & 59.2
& 65.1 & 58.8
& 55.0 & 91.4 \\

GlimpsePrune~\cite{zeng2026glimpse}
& 10\% & 41.5\%
& \textbf{74.3} & 58.7
& 44.1 & 16.9
& \textbf{81.6} & 63.3
& 65.8 & 61.4
& 58.3 & 96.8 \\

RLTR (Ours)
& 10\% & 35.1\%
& 70.3 & 58.4
& \textbf{45.6} & \textbf{17.5}
& 80.9 & 63.1
& \textbf{66.6} & 59.7
& 57.8 & 95.9 \\

\specialrule{\lightrulewidth}{0pt}{\belowrulesep}

VisionZip~\cite{yang2025visionzip}
& 30\% & \textbf{45.3\%}
& 72.8 & 57.7
& 45.3 & 18.5
& 81.8 & 61.8
& 65.9 & 53.8
& 57.2 & 95.0 \\

FastV~\cite{chen2024image}
& 30\% & 49.0\%
& 72.8 & 56.2
& 45.9 & 18.4
& 79.4 & 61.4
& 66.2 & 61.7
& 57.8 & 95.9 \\

CDPruner~\cite{zhang2026beyond}
& 30\% & 45.8\%
& 74.0 & 59.0
& 44.2 & 17.9
& 83.0 & 63.2
& 66.4 & 54.3
& 57.8 & 96.0 \\

SparseVLM~\cite{zhang2024sparsevlm}
& 30\% & 55.8\%
& 75.5 & 60.7
& 47.1 & 19.4
& 83.2 & 64.8
& 66.4 & \textbf{63.9}
& \textbf{60.1} & \textbf{99.9} \\

VisionSelector~\cite{zhu2025visionselector}
& 30\% & 51.8\%
& 74.7 & 59.0
& 46.6 & 18.2
& 81.8 & 62.7
& 64.4 & 62.4
& 58.7 & 97.5 \\

GlimpsePrune~\cite{zeng2026glimpse}
& 30\% & 59.9\%
& 75.3 & \textbf{60.8}
& \textbf{47.2} & \textbf{19.5}
& 82.8 & \textbf{64.9}
& \textbf{66.5} & 63.8
& \textbf{60.1} & 99.8 \\

RLTR (Ours)
& 30\% & 50.3\%
& \textbf{75.7} & 59.2
& 46.4 & 19.1
& \textbf{83.3} & 63.6
& 65.6 & 62.8
& 59.5 & 98.8 \\

\specialrule{\heavyrulewidth}{0pt}{0pt}
\end{tabular}
}
\caption{
Main results on Qwen3-VL and LLaVA-1.5 across multiple compression budgets.
We report individual benchmark scores, average scores, performance retention, and relative end-to-end inference FLOPs.
MME is normalized when computing the overall average score.
Bold denotes the best result in each column at the same retention ratio.
}
\label{tab:main_results}
\end{table*}

\noindent\textbf{Trajectory Reward.}
At each stage, the retained visual tokens are passed to the frozen target VLM. Their task utility is measured by the token-normalized likelihood of the ground-truth answer:
\begin{equation}
r_g^{(k)}
=
\frac{1}{L}
\sum_{t=1}^{L}
\log p_\phi
\left(
y_t\mid y_{<t},\tilde T,\tilde V_g^{(k)}
\right),
\end{equation}
where \(L\) is the answer length and \(\phi\) denotes the frozen VLM parameters. We aggregate feedback across budgets into the reward associated with the sampled ranking:
\begin{equation}
R_g
=
\sum_{k=1}^{K}w_k r_g^{(k)},
\qquad
\sum_{k=1}^{K}w_k=1,
\label{eq:trajectory_reward}
\end{equation}
where \(w_k\) controls the contribution of stage \(k\). This reward evaluates the sampled ordered prefix through its induced multi-budget mask trajectory.

\noindent\textbf{Group-Relative Policy Optimization.}
For each input, we normalize the rewards of its \(G\) sampled ordered prefixes to obtain group-relative advantages:
\begin{equation}
A_g
=
\frac{R_g-\mu_R}{\sigma_R+\delta},
\end{equation}
where \(\mu_R\) and \(\sigma_R\) are the group reward mean and standard deviation, and \(\delta\) ensures numerical stability. Since ordered prefixes are sampled by the behavior policy \(\pi_{\theta_{\mathrm{old}}}\), we define the action-level importance ratio as
\begin{equation}
\varrho_g(\theta)
=
\frac{
\pi_\theta(\mathbf{a}_g\mid I,T)
}{
\pi_{\theta_{\mathrm{old}}}(\mathbf{a}_g\mid I,T)
}.
\end{equation}
The pruner is optimized using a clipped objective with reference-policy regularization:
\begin{equation}
\begin{aligned}
\mathcal{L}_{\mathrm{RL}}
={}&
-\frac{1}{G}\sum_{g=1}^{G}
\min\Big[
\varrho_g(\theta)A_g,\\
&\operatorname{clip}
\left(
\varrho_g(\theta),
1-\varepsilon,
1+\varepsilon
\right)A_g
\Big]\\
&+
\beta\widehat D_{\mathrm{KL}}
\left(
\pi_\theta\Vert\pi_{\mathrm{ref}}
\right),
\end{aligned}
\label{eq:rl_objective}
\end{equation}
where \(\varepsilon\) is the clipping threshold and \(\beta\) controls KL regularization. The reference policy \(\pi_{\mathrm{ref}}\) is obtained through supervised warm-starting and remains frozen during reinforcement learning. Thus, multi-budget feedback updates the shared ranking policy while the clipped action-level ratio and KL term stabilize policy optimization.

\section{Experiments}
\subsection{Experimental Setup}

\noindent\textbf{Training Data.}
We warm-start RLTR using \(19{,}978\) instruction samples from the training splits of DocVQA~\cite{mathew2021docvqa}, LLaVA-80K~\cite{liu2023visual}, A-OKVQA~\cite{schwenk2022aokvqa}, ChartQA~\cite{masry2022chartqa}, MathVista~\cite{lu2024mathvista}, COCO Caption~\cite{chen2015microsoft}, Flickr30K~\cite{plummer2015flickr30k}, ShareGPT4V~\cite{chen2024sharegpt4v}, and RefCOCOg~\cite{yu2016modeling}. The resulting mixture covers VQA, reasoning, captioning, and grounding tasks. We remove duplicate samples both within and across data sources and exclude all evaluation-split samples to prevent data leakage. The RL stage uses a randomly sampled \(10\%\) subset of this deduplicated training mixture during policy optimization.

\begin{table}[t]
\centering

\footnotesize
\setlength{\tabcolsep}{2.6pt}
\renewcommand{\arraystretch}{0.94}

\resizebox{\columnwidth}{!}{%
\begin{tabular}{llcccc}
\toprule
Backbone &
Method &
Keep &
TTFT (ms)$\downarrow$ &
$\Delta$Mem. (MB)$\downarrow$ &
Tok./s$\uparrow$ \\

\specialrule{\lightrulewidth}{\aboverulesep}{0pt}

\multirow{6}{*}{Qwen3-VL}
& VisionZip
& 20\%
& \textbf{44.3}
& 214.3
& \textbf{58.4} \\

& SparseVLM
& 20\%
& 59.0
& 214.3
& 35.6 \\

& RLTR
& 20\%
& 46.7
& \textbf{47.3}
& 56.7 \\

\cmidrule(lr){2-6}

& VisionZip
& 40\%
& \textbf{43.7}
& 214.3
& \textbf{59.7} \\

& SparseVLM
& 40\%
& 59.4
& 214.3
& 34.9 \\

& RLTR
& 40\%
& 47.6
& \textbf{47.3}
& 56.8 \\

\midrule

\multirow{6}{*}{LLaVA-1.5}
& VisionZip
& 20\%
& 44.4
& \textbf{87.3}
& \textbf{62.8} \\

& SparseVLM
& 20\%
& 62.3
& 162.0
& 37.8 \\

& RLTR
& 20\%
& \textbf{43.3}
& 123.2
& 61.4 \\

\cmidrule(lr){2-6}

& VisionZip
& 40\%
& 57.0
& \textbf{156.9}
& \textbf{60.6} \\

& SparseVLM
& 40\%
& 71.8
& 207.3
& 37.8 \\

& RLTR
& 40\%
& \textbf{53.2}
& 192.6
& 60.3 \\

\specialrule{\heavyrulewidth}{0pt}{0pt}
\end{tabular}%
}
\caption{
End-to-end hardware efficiency on Qwen3-VL-2B and LLaVA-1.5-7B.
Measurements use one NVIDIA H20 GPU, BF16 precision, and batch size 1.
}
\label{tab:hardware_efficiency}

\end{table}

\begin{table}[!t]
\centering

\scriptsize
\setlength{\tabcolsep}{0.5pt}
\renewcommand{\arraystretch}{0.96}
\resizebox{\columnwidth}{!}{
\begin{tabular}{clccc|ccc}
\toprule
\multirow{2}{*}{Category} &
\multirow{2}{*}{Architecture} &
\multicolumn{3}{c|}{Training Cost} &
\multicolumn{3}{c}{Avg. Ret. (\%)} \\[-2pt]
\cmidrule(lr){3-5}
\cmidrule(lr){6-8}
& &
\shortstack{Params\\(M)} &
\shortstack{GPU Hours\\(h)} &
\shortstack{Peak Mem.\\(GB)} &
10\% & 20\% & 30\% \\
\midrule

\multirow{2}{*}{\shortstack[c]{Vision-Only\\Pruners}}
& Dynamic-LLaVA
& 78.3 & 3.11 & 39.4
& 84.1 & 92.2 & 94.9 \\

& VisionSelector
& 80.0 & 3.14 & 39.2
& 75.3 & 83.7 & 89.6 \\

\midrule

\multirow{5}{*}{\shortstack[c]{Vision--Text\\Pruners}}
& Glimpse
& 80.3 & 3.15 & 39.7
& 78.0 & 88.0 & 92.5 \\

& CaCoVID
& 79.1 & 3.13 & 40.1
& 85.9 & 92.3 & 94.9 \\

\cmidrule[\lightrulewidth]{2-8}

& Direct Fusion
& 75.5 & 2.83 & 38.6
& 82.3 & 90.8 & 94.8 \\

& Sequential Fusion
& 75.5 & 2.83 & 38.6
& 83.9 & 91.7 & \textbf{95.3} \\

& \textbf{Text-Residual (Ours)}
& 75.5 & 2.83 & 38.6
& \textbf{88.4} & \textbf{92.4} & 95.1 \\

\bottomrule
\end{tabular}
}
\caption{
Ablation on pruner architectures.
Four baselines follow open-source designs, while Direct and Sequential Fusion ablate our residual formulation.
All variants use comparable parameters and identical training settings.
}
\label{tab:ablation_architecture}
\end{table}

\noindent\textbf{Training Details.}
We use Qwen3-VL-2B and LLaVA-1.5-7B as frozen VLMs and optimize the three-block RLTR pruner. The pruners contain \(75.5\)M and \(324.6\)M trainable parameters, respectively. We set the residual scale to \(\eta=0.1\). We warm-start the ranking policy for one epoch in BF16 with a learning rate of \(2\times10^{-5}\) and a warmup ratio of \(0.1\). RL is initialized from this checkpoint. For each input, we sample \(G=20\) rankings, each inducing a trajectory over \(K=4\) retention ratios, \(\{0.40,0.30,0.20,0.10\}\). Their reward weights are \(\{0.25,0.25,0.25,0.25\}\), respectively. We set the Gumbel exploration scale to \(\lambda=0.05\), the clipping threshold to \(\varepsilon=0.1\), and the KL coefficient to \(\beta=0.01\). RL training runs for one epoch with a learning rate of \(1\times10^{-5}\).

\noindent\textbf{Benchmarks and Metrics.}
For a comprehensive evaluation, we evaluate all methods with \texttt{lmms-eval}~\cite{zhang2025lmmseval} on GQA~\cite{hudson2019gqa}, VQAv2~\cite{goyal2019making}, SEED-Bench~\cite{li2023seed}, OCRBench~\cite{liu2024ocrbench}, TextVQA~\cite{singh2019towards}, POPE~\cite{li2023evaluating}, ScienceQA-Image~\cite{lu2022learn}, and MME~\cite{fu2026mme}. These benchmarks cover VQA, perception, OCR, hallucination, and scientific reasoning. We report relative FLOPs and performance retention normalized by the unpruned backbone, and compare the resulting efficiency--performance Pareto frontiers across retention ratios.

\subsection{Main Results}

\noindent\textbf{Results on Qwen3-VL.}
The top row of Figure~\ref{fig:main_pareto} shows RLTR's computation--performance trade-off relative to training-free methods, while Table~\ref{tab:main_results} additionally compares it with training-based baselines. At a \(10\%\) keep ratio, RLTR retains \(88.4\%\) of full-model performance at \(65.7\%\) relative FLOPs. It outperforms VisionSelector and GlimpsePrune by \(4.3\) and \(0.7\) performance points while using \(3.2\) and \(5.1\) fewer FLOPs points, respectively. This advantage persists at \(30\%\) retention, where RLTR achieves \(95.1\%\) performance retention at \(73.6\%\) relative FLOPs. The strongest baseline, PDrop, retains \(93.5\%\) while requiring \(86.0\%\) relative FLOPs; RLTR therefore improves retention by \(1.6\) points while using \(12.4\) fewer FLOPs points. The gains are particularly pronounced on text-intensive tasks. At \(10\%\) retention, RLTR reaches \(70.3\) on TextVQA and \(45.1\) on OCRBench, exceeding the strongest baselines by \(4.0\) and \(6.8\) points, respectively. These results support the effectiveness of text-residual guidance in identifying instruction-relevant visual evidence.

\begin{figure}[!t]
    \centering
    \includegraphics[width=\columnwidth]{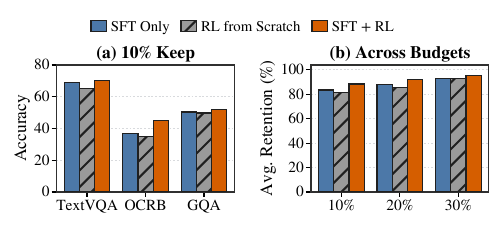}
    \caption{
    Effect of supervised initialization and reinforcement learning on Qwen3-VL. (a) Benchmark scores at 10\% token retention. (b) Average performance retention across compression budgets.
    }
    \label{fig:ablation_rl_training}
\end{figure}

\begin{table}[!t]
\centering

\scriptsize
\setlength{\tabcolsep}{1.5pt}
\renewcommand{\arraystretch}{0.94}
\resizebox{\columnwidth}{!}{
\begin{tabular}{lcc|ccccc}
\toprule
\multirow{2}{*}{Scheme} &
\multirow{2}{*}{\shortstack{Train Ratios\\(\%)}} &
\multirow{2}{*}{\shortstack{Time\\(h)}} &
\multicolumn{5}{c}{Test Avg. Ret. (\%)} \\
\cmidrule(lr){4-8}
& & & 10 & 15$^\dagger$ & 20 & 25$^\dagger$ & 30 \\
\midrule

\multirow{3}{*}{Single SFT}
& 10 & 1.01
& \textbf{88.5} & 89.2 & 90.8 & 91.4 & 92.9 \\
& 20 & 1.01
& 83.4 & 86.5 & \textbf{92.4} & 92.7 & 93.5 \\
& 30 & 1.01
& 80.2 & 82.9 & 85.1 & 90.3 & \textbf{95.4} \\

\midrule

\multirow{3}{*}{Single RL}
& 10 & 0.53
& 88.4 & 89.0 & 89.6 & 90.9 & 92.5 \\
& 20 & 0.53
& 82.6 & 86.7 & 92.2 & 92.5 & 93.1 \\
& 30 & 0.53
& 81.4 & 83.5 & 85.5 & 89.4 & \textbf{95.4} \\

\midrule

Multi SFT
& (40,30,20,10) & 4.4
& 87.9 & 88.4 & 92.3 & 93.1 & 94.9 \\

\textbf{Trajectory RL}
& \{40,30,20,10\} & 2.5
& 88.4 & \textbf{90.3} & \textbf{92.4} & \textbf{93.2} & 95.1 \\

\bottomrule
\end{tabular}
}
\caption{
Single- and multi-budget training on Qwen3-VL.
Each single-budget row uses a separate policy.
\(\dagger\) marks unseen interpolation budgets.
}
\label{tab:ablation_trajectory}
\end{table}

\begin{table*}[!t]
\centering

\small
\setlength{\tabcolsep}{3.5pt}
\renewcommand{\arraystretch}{0.94}
\resizebox{\textwidth}{!}{
\begin{tabular}{lcc|cc|cc|cc|cc}
\toprule
\multirow{2}{*}{Setting} &
\multicolumn{2}{c|}{VQA} &
\multicolumn{2}{c|}{Text/OCR} &
\multicolumn{2}{c|}{Perception} &
\multicolumn{2}{c|}{Reasoning} &
\multicolumn{2}{c}{Average} \\[-2pt]
\cmidrule(lr){2-3}
\cmidrule(lr){4-5}
\cmidrule(lr){6-7}
\cmidrule(lr){8-9}
\cmidrule(lr){10-11}
&
VQAv2 & GQA &
TextVQA & OCRB &
POPE & SEED &
SQA & MME &
Score & Ret. \\

\midrule

\textbf{Default}: \(B=3,\ \mathrm{lr}=1\times10^{-5},\ \beta=0.01,\ \lambda=0.05,\ \eta=0.1\)
& 74.2 & 52.1
& 70.3 & \textbf{45.1}
& \textbf{83.6} & \textbf{69.6}
& 84.3 & \textbf{63.6}
& \textbf{67.8} & \textbf{88.4} \\

\midrule

\(B=1,\ \mathrm{lr}=1\times10^{-5},\ \beta=0.01,\ \lambda=0.05,\ \eta=0.1\)
& 71.2 & 49.5
& 65.6 & 41.9
& 79.7 & 66.0
& 80.2 & 57.5
& 64.0 & 83.3 \\

\(B=2,\ \mathrm{lr}=1\times10^{-5},\ \beta=0.01,\ \lambda=0.05,\ \eta=0.1\)
& 73.4 & 51.6
& 67.8 & 43.2
& 82.6 & 68.4
& 82.5 & 61.6
& 66.4 & 86.5 \\

\(B=4,\ \mathrm{lr}=1\times10^{-5},\ \beta=0.01,\ \lambda=0.05,\ \eta=0.1\)
& 74.1 & 52.1
& \textbf{70.5} & \textbf{45.1}
& 83.5 & \textbf{69.6}
& \textbf{84.5} & 63.4
& \textbf{67.8} & \textbf{88.4} \\

\midrule

\(B=3,\ \mathrm{lr}=5\times10^{-5},\ \beta=0.01,\ \lambda=0.05,\ \eta=0.1\)
& 64.5 & 43.2
& 61.3 & 40.6
& 72.4 & 59.7
& 75.4 & 55.2
& 59.0 & 76.9 \\

\(B=3,\ \mathrm{lr}=5\times10^{-6},\ \beta=0.01,\ \lambda=0.05,\ \eta=0.1\)
& 73.2 & 51.4
& 67.8 & 44.3
& 80.1 & 67.3
& 83.3 & 61.2
& 66.1 & 86.1 \\

\midrule

\(B=3,\ \mathrm{lr}=1\times10^{-5},\ \beta=0.05,\ \lambda=0.05,\ \eta=0.1\)
& 72.4 & 50.6
& 67.7 & 43.2
& 82.1 & 68.9
& 82.6 & 61.4
& 66.1 & 86.1 \\

\(B=3,\ \mathrm{lr}=1\times10^{-5},\ \beta=0.005,\ \lambda=0.05,\ \eta=0.1\)
& 73.9 & 51.4
& 69.6 & 44.2
& 82.8 & \textbf{69.6}
& 84.2 & 63.5
& 67.4 & 87.8 \\

\midrule

\(B=3,\ \mathrm{lr}=1\times10^{-5},\ \beta=0.01,\ \lambda=0.01,\ \eta=0.1\)
& \textbf{74.3} & \textbf{52.3}
& 65.7 & 42.5
& 83.2 & \textbf{69.6}
& 83.1 & 62.2
& 66.6 & 86.8 \\

\(B=3,\ \mathrm{lr}=1\times10^{-5},\ \beta=0.01,\ \lambda=0.005,\ \eta=0.1\)
& 73.5 & 51.2
& 69.8 & 43.9
& 82.6 & 68.5
& 84.2 & 62.1
& 67.0 & 87.2 \\

\midrule

\(B=3,\ \mathrm{lr}=1\times10^{-5},\ \beta=0.01,\ \lambda=0.05,\ \eta=0.5\)
& 63.2 & 41.8
& 61.4 & 40.7
& 71.7 & 58.5
& 72.3 & 56.2
& 58.2 & 75.9 \\

\bottomrule
\end{tabular}
}
\caption{
Each row reports the complete configuration, with one hyperparameter varied from the default.
MME is normalized when computing the average.
Bold denotes the best result in each column.
}
\label{tab:ablation_hyperparameters}
\end{table*}

\noindent\textbf{Results on LLaVA-1.5.}
The bottom row of Figure~\ref{fig:main_pareto} shows that pruning inside the language model preserves more performance but incurs additional computation. At \(10\%\) retention, SparseVLM preserves \(97.2\%\) of full-model performance, compared with \(95.9\%\) for RLTR, but requires \(40.7\%\) relative FLOPs, \(5.6\) points more than RLTR. At \(30\%\), SparseVLM improves retention by \(1.1\) points while requiring \(5.5\) additional FLOPs points. GlimpsePrune exhibits a similar trade-off, requiring \(6.4\) and \(9.6\) additional FLOPs points for \(0.9\) and \(1.0\) higher retention at the two budgets. In contrast, RLTR dominates VisionSelector: it improves retention by \(4.5\) and \(1.3\) points while using \(0.5\) and \(1.5\) fewer FLOPs points at \(10\%\) and \(30\%\), respectively. RLTR also outperforms CDPruner by \(6.4\) and \(2.8\) performance points for only \(4.6\) and \(4.5\) additional FLOPs points. RLTR therefore provides intermediate Pareto-optimal operating points between efficient pre-LLM pruning and more computationally expensive pruning inside the language model.

\noindent\textbf{Hardware Efficiency.}
Table~\ref{tab:hardware_efficiency} reports end-to-end efficiency on Qwen3-VL and LLaVA-1.5 at \(20\%\) and \(40\%\) retention. On Qwen3-VL at \(20\%\), RLTR achieves \(46.7\) ms TTFT and \(56.7\) tokens/s, close to VisionZip, while reducing incremental peak memory from \(214.3\) to \(47.3\) MB. VisionZip and SparseVLM materialize full attention matrices before pruning, causing their memory peaks to occur before the keep ratio takes effect. This effect is particularly pronounced on Qwen3-VL because importance estimation precedes visual-token merging and operates on roughly \(1{,}000\) tokens. LLaVA processes fewer visual tokens along a different implementation path, so its peak memory is more influenced by post-pruning computation and varies with the keep ratio. On LLaVA-1.5, RLTR achieves the lowest TTFT at both ratios. At \(40\%\), it reduces TTFT from \(57.0\) to \(53.2\) ms relative to VisionZip while maintaining similar throughput. Overall, RLTR achieves competitive latency and throughput without attention-induced memory peaks.

\subsection{Ablation Study}
\noindent\textbf{Ablation on Pruner Architecture.}
We compare Text-Residual with four open-source pruner architectures and two fusion variants under identical training settings. Table~\ref{tab:ablation_architecture} groups them by whether token selection uses visual features alone or incorporates textual information. Text-Residual performs best at \(10\%\) and \(20\%\) retention, reaching \(88.4\%\) and \(92.4\%\), respectively. At \(10\%\), it surpasses CaCoVID, Direct Fusion, and Sequential Fusion by \(2.5\), \(6.1\), and \(4.5\) points. Sequential Fusion is only \(0.2\) points higher at \(30\%\). These results show that residual textual guidance provides its largest benefit under aggressive compression while remaining competitive at milder budgets. 

\noindent\textbf{Ablation on RL Training.}
This ablation examines the importance of applying RL after supervised initialization to explore stronger visual pruning policies. As shown in Figure~\ref{fig:ablation_rl_training}, RL from Scratch consistently underperforms SFT Only, indicating that supervised initialization provides a stable ranking policy. Building on this initialization, SFT + RL performs best across all budgets. It improves average retention over SFT Only by \(4.9\), \(4.4\), and \(2.1\) points at \(10\%\), \(20\%\), and \(30\%\) retention, respectively. At \(10\%\), the gain reaches \(8.4\) points on OCRBench, showing that task-level feedback helps preserve fine-grained evidence beyond supervised learning.

\noindent\textbf{Ablation on Trajectory Optimization.}
After supervised warm-starting, we apply trajectory optimization to reduce the policy's sensitivity to compression budgets. As shown in Table~\ref{tab:ablation_trajectory}, single-budget policies perform well near their training ratios but transfer poorly to other budgets. For example, Single SFT trained at \(30\%\) drops from \(95.4\%\) retention at \(30\%\) to \(80.2\%\) at \(10\%\). Starting from the warm-started policy, Trajectory RL instead maintains \(88.4\%\)--\(95.1\%\) retention with a single policy. It performs best at the unseen \(15\%\) and \(25\%\) ratios and remains within \(0.3\) points of the best specialized policies at the seen budgets. It also consistently outperforms Multi SFT. Excluding the shared supervised warm-start cost, the subsequent trajectory-optimization stage takes \(2\) hours, compared with \(4\) hours for Multi SFT, demonstrating the benefit of coupling feedback across budgets.

\noindent\textbf{Ablation on Hyperparameters.}
We vary one hyperparameter at a time around the default configuration. As shown in Table~\ref{tab:ablation_hyperparameters}, increasing the pruner depth from \(B=1\) to \(B=3\) improves retention from \(83.3\%\) to \(88.4\%\), while \(B=4\) provides no further gain. The learning rate and residual scale have larger effects. Increasing the learning rate to \(5\times10^{-5}\) or the residual scale to \(\eta=0.5\) reduces retention to \(76.9\%\) and \(75.9\%\), respectively. Moderate variations in \(\beta\) and \(\lambda\) produce smaller degradation. We therefore use \(B=3\), \(\mathrm{lr}=1\times10^{-5}\), \(\beta=0.01\), \(\lambda=0.05\), and \(\eta=0.1\).

\section{Conclusion}
RLTR combines text-residual token scoring with progressive multi-budget policy optimization. Target-model feedback jointly refines nested selections across budgets. Experiments on Qwen3-VL and LLaVA-1.5 demonstrate competitive performance--efficiency trade-offs, supported by ablations of residual scoring, supervised initialization, and trajectory optimization. Future work will reduce training costs and extend RLTR to broader multimodal settings.

\section*{Ethics Statement}
RLTR aims to reduce the computational cost of vision--language models. Visual token pruning may discard critical evidence and affect reliability, particularly in safety-sensitive applications. Pruning does not eliminate biases, hallucinations, or privacy risks inherited from the underlying models and data. Deployment should respect applicable licenses and privacy requirements and include task-specific evaluation and appropriate human oversight.

\section*{Acknowledgments}
We sincerely thank the students and engineers at the Data Intelligence Research Center, Shanghai Jiao Tong University, for their assistance during the development of this work. This work was supported by NSF China under Grant No.T2421002, 92579104, 62525209, T2542021.

\bibliography{aaai2027}

@article{liu2023visual,
  title={Visual instruction tuning},
  author={Liu, Haotian and Li, Chunyuan and Wu, Qingyang and Lee, Yong Jae},
  journal={Advances in neural information processing systems},
  volume={36},
  pages={34892--34916},
  year={2023}
}

@inproceedings{hudson2019gqa,
  title={Gqa: A new dataset for real-world visual reasoning and compositional question answering},
  author={Hudson, Drew A and Manning, Christopher D},
  booktitle={Proceedings of the IEEE/CVF conference on computer vision and pattern recognition},
  pages={6700--6709},
  year={2019}
}

@inproceedings{kim2022ocr,
  title={Ocr-free document understanding transformer},
  author={Kim, Geewook and Hong, Teakgyu and Yim, Moonbin and Nam, JeongYeon and Park, Jinyoung and Yim, Jinyeong and Hwang, Wonseok and Yun, Sangdoo and Han, Dongyoon and Park, Seunghyun},
  booktitle={European Conference on Computer Vision},
  pages={498--517},
  year={2022},
  organization={Springer}
}

@inproceedings{huang2022layoutlmv3,
  title={Layoutlmv3: Pre-training for document ai with unified text and image masking},
  author={Huang, Yupan and Lv, Tengchao and Cui, Lei and Lu, Yutong and Wei, Furu},
  booktitle={Proceedings of the 30th ACM international conference on multimedia},
  pages={4083--4091},
  year={2022}
}

@inproceedings{bolya2023token,
  title     = {Token Merging: Your {ViT} but Faster},
  author    = {Bolya, Daniel and Fu, Cheng-Yang and Dai, Xiaoliang and
               Zhang, Peizhao and Feichtenhofer, Christoph and Hoffman, Judy},
  booktitle = {International Conference on Learning Representations},
  year      = {2023}
}

@inproceedings{chen2024image,
  title={An image is worth 1/2 tokens after layer 2: Plug-and-play inference acceleration for large vision-language models},
  author={Chen, Liang and Zhao, Haozhe and Liu, Tianyu and Bai, Shuai and Lin, Junyang and Zhou, Chang and Chang, Baobao},
  booktitle={European Conference on Computer Vision},
  pages={19--35},
  year={2024},
  organization={Springer}
}

@article{zhang2026beyond,
  title={Beyond attention or similarity: Maximizing conditional diversity for token pruning in mllms},
  author={Zhang, Qizhe and Liu, Mengzhen and Li, Lichen and Lu, Ming and Zhang, Yuan and Pan, Junwen and She, Qi and Zhang, Shanghang},
  journal={Advances in Neural Information Processing Systems},
  volume={38},
  pages={25438--25468},
  year={2026}
}

@inproceedings{yang2025topv,
  title={Topv: Compatible token pruning with inference time optimization for fast and low-memory multimodal vision language model},
  author={Yang, Cheng and Sui, Yang and Xiao, Jinqi and Huang, Lingyi and Gong, Yu and Li, Chendi and Yan, Jinghua and Bai, Yu and Sadayappan, Ponnuswamy and Hu, Xia and others},
  booktitle={Proceedings of the Computer Vision and Pattern Recognition Conference},
  pages={19803--19813},
  year={2025}
}

@inproceedings{huang2025dynamic,
  title={Dynamic-llava: Efficient multimodal large language models via dynamic vision-language context sparsification},
  author={Huang, Wenxuan and Zhai, Zijie and Shen, Yunhang and Cao, Shaosheng and Zhao, Fei and Xu, Xiangfeng and Ye, Zheyu and Lin, Shaohui},
  booktitle={International Conference on Learning Representations},
  volume={2025},
  pages={69927--69955},
  year={2025}
}

@inproceedings{ma2026contribution,
  title={Contribution-aware token compression for efficient video understanding via reinforcement learning},
  author={Ma, Yinchao and Zhou, Qiang and Wang, Zhibin and Chen, Xianing and Yang, Hanqing and Song, Jun and Zheng, Bo},
  booktitle={Proceedings of the AAAI Conference on Artificial Intelligence},
  volume={40},
  pages={24317--24325},
  year={2026}
}

@article{wu2025marc,
  title={MARC: Memory-Augmented RL Token Compression for Efficient Video Understanding},
  author={Wu, Peiran and Yu, Zhuorui and Liu, Yunze and Wu, Chi-Hao and Zhou, Enmin and Shen, Junxiao},
  journal={arXiv preprint arXiv:2510.07915},
  year={2025}
}

@inproceedings{he2016deep,
  title={Deep residual learning for image recognition},
  author={He, Kaiming and Zhang, Xiangyu and Ren, Shaoqing and Sun, Jian},
  booktitle={Proceedings of the IEEE conference on computer vision and pattern recognition},
  pages={770--778},
  year={2016}
}

@article{yang2025qwen3,
  title={Qwen3-vl technical report},
  author={Bai, Shuai and Cai, Yuxuan and Chen, Ruizhe and Chen, Keqin and Chen, Xionghui and Cheng, Zesen and Deng, Lianghao and Ding, Wei and Gao, Chang and Ge, Chunjiang and others},
  journal={arXiv preprint arXiv:2511.21631},
  year={2025}
}

@inproceedings{li2024llava,
  title={Improved baselines with visual instruction tuning},
  author={Liu, Haotian and Li, Chunyuan and Li, Yuheng and Lee, Yong Jae},
  booktitle={2024 IEEE/CVF Conference on Computer Vision and Pattern Recognition (CVPR)},
  pages={26286--26296},
  year={2024},
  organization={IEEE}
}

@article{zhang2024sparsevlm,
  title={Sparsevlm: Visual token sparsification for efficient vision-language model inference},
  author={Zhang, Yuan and Fan, Chun-Kai and Ma, Junpeng and Zheng, Wenzhao and Huang, Tao and Cheng, Kuan and Gudovskiy, Denis and Okuno, Tomoyuki and Nakata, Yohei and Keutzer, Kurt and others},
  journal={arXiv preprint arXiv:2410.04417},
  year={2024}
}

@article{liang2026pyramid,
  title={Pyramid token pruning for high-resolution large vision-language models via region, token, and instruction-guided importance},
  author={Liang, Yuxuan and Li, Xu and Chen, Xiaolei and Chen, Haotian and Zhen, Yi and Liu, Zhe and Zhu, Rui and Li, Bin and Xue, Xiangyang},
  journal={IEEE Transactions on Circuits and Systems for Video Technology},
  year={2026},
  publisher={IEEE}
}

@inproceedings{yang2025visionzip,
  title={Visionzip: Longer is better but not necessary in vision language models},
  author={Yang, Senqiao and Chen, Yukang and Tian, Zhuotao and Wang, Chengyao and Li, Jingyao and Yu, Bei and Jia, Jiaya},
  booktitle={Proceedings of the IEEE/CVF Conference on Computer Vision and Pattern Recognition},
  pages={19792--19802},
  year={2025}
}

@inproceedings{shang2025llava,
  title={Llava-prumerge: Adaptive token reduction for efficient large multimodal models},
  author={Shang, Yuzhang and Cai, Mu and Xu, Bingxin and Lee, Yong Jae and Yan, Yan},
  booktitle={Proceedings of the IEEE/CVF International Conference on Computer Vision},
  pages={22857--22867},
  year={2025}
}

@inproceedings{alvar2025divprune,
  title={Divprune: Diversity-based visual token pruning for large multimodal models},
  author={Alvar, Saeed Ranjbar and Singh, Gursimran and Akbari, Mohammad and Zhang, Yong},
  booktitle={Proceedings of the Computer Vision and Pattern Recognition Conference},
  pages={9392--9401},
  year={2025}
}

@inproceedings{ye2025fit,
  title={Fit and prune: Fast and training-free visual token pruning for multi-modal large language models},
  author={Ye, Weihao and Wu, Qiong and Lin, Wenhao and Zhou, Yiyi},
  booktitle={Proceedings of the AAAI Conference on Artificial Intelligence},
  volume={39},
  pages={22128--22136},
  year={2025}
}

@inproceedings{liu2026hiprune,
  title={Hiprune: Training-free visual token pruning via hierarchical attention in vision-language models (student abstract)},
  author={Liu, Jizhihui and Zhu, Guangdao and Du, Feiyi},
  booktitle={Proceedings of the AAAI Conference on Artificial Intelligence},
  volume={40},
  pages={41275--41277},
  year={2026}
}

@article{cao2026language,
  title={Language-guided token compression with reinforcement learning in large vision-language models},
  author={Cao, Sihan and Zhang, Jianwei and Zheng, Pengcheng and Yan, Jiaxin and Qin, Caiyan and Ye, Yalan and Dong, Wei and Wang, Peng and Yang, Yang and Zhang, Chaoning},
  journal={arXiv preprint arXiv:2603.13394},
  year={2026}
}

@article{huang2026grip,
  title={GRIP-VLM: Group-Relative Importance Pruning for Efficient Vision-Language Models},
  author={Huang, Mingzhe and Wang, Weijun and Ding, Xin and Mi, Liang and Wen, Hao and Li, Yuanchun and Pang, Lichen and Yang, Shansong and Liu, Yunxin and Cao, Ting},
  journal={arXiv preprint arXiv:2605.13375},
  year={2026}
}

@inproceedings{kool2019stochastic,
  title={Stochastic beams and where to find them: The gumbel-top-k trick for sampling sequences without replacement},
  author={Kool, Wouter and Van Hoof, Herke and Welling, Max},
  booktitle={International conference on machine learning},
  pages={3499--3508},
  year={2019},
  organization={PMLR}
}

@inproceedings{singh2019towards,
  title     = {Towards {VQA} Models That Can Read},
  author    = {Singh, Amanpreet and Natarajan, Vivek and Shah, Meet and
               Jiang, Yu and Chen, Xinlei and Batra, Dhruv and
               Parikh, Devi and Rohrbach, Marcus},
  booktitle = {Proceedings of the IEEE/CVF Conference on Computer Vision and Pattern Recognition},
  pages     = {8317--8326},
  year      = {2019},
  doi       = {10.1109/CVPR.2019.00851}
}

@inproceedings{mathew2021docvqa,
  title={Docvqa: A dataset for vqa on document images},
  author={Mathew, Minesh and Karatzas, Dimosthenis and Jawahar, CV},
  booktitle={Proceedings of the IEEE/CVF winter conference on applications of computer vision},
  pages={2200--2209},
  year={2021}
}

@inproceedings{schwenk2022aokvqa,
  title     = {{A-OKVQA}: A Benchmark for Visual Question Answering Using World Knowledge},
  author    = {Schwenk, Dustin and Khandelwal, Apoorv and Clark, Christopher and
               Marino, Kenneth and Mottaghi, Roozbeh},
  booktitle = {Proceedings of the European Conference on Computer Vision},
  pages     = {146--162},
  year      = {2022},
  doi       = {10.1007/978-3-031-20074-8_9}
}

@inproceedings{masry2022chartqa,
  title={Chartqa: A benchmark for question answering about charts with visual and logical reasoning},
  author={Masry, Ahmed and Tan, Jia Qing and Joty, Shafiq and Hoque, Enamul and others},
  booktitle={Findings of the association for computational linguistics: ACL 2022},
  pages={2263--2279},
  year={2022}
}

@inproceedings{lu2024mathvista,
  title={Mathvista: Evaluating mathematical reasoning of foundation models in visual contexts},
  author={Lu, Pan and Bansal, Hritik and Xia, Tony and Liu, Jiacheng and Li, Chunyuan and Hajishirzi, Hannaneh and Cheng, Hao and Chang, Kai-Wei and Galley, Michel and Gao, Jianfeng},
  booktitle={International Conference on Learning Representations},
  volume={2024},
  pages={23439--23554},
  year={2024}
}

@article{chen2015microsoft,
  title         = {Microsoft {COCO} Captions: Data Collection and Evaluation Server},
  author        = {Chen, Xinlei and Fang, Hao and Lin, Tsung-Yi and
                   Vedantam, Ramakrishna and Gupta, Saurabh and
                   Doll{\'a}r, Piotr and Zitnick, C. Lawrence},
  journal       = {arXiv preprint arXiv:1504.00325},
  year          = {2015},
  eprint        = {1504.00325},
  archivePrefix = {arXiv},
  primaryClass  = {cs.CV}
}

@inproceedings{plummer2015flickr30k,
  title={Flickr30k entities: Collecting region-to-phrase correspondences for richer image-to-sentence models},
  author={Plummer, Bryan A and Wang, Liwei and Cervantes, Chris M and Caicedo, Juan C and Hockenmaier, Julia and Lazebnik, Svetlana},
  booktitle={Proceedings of the IEEE international conference on computer vision},
  pages={2641--2649},
  year={2015}
}

@inproceedings{chen2024sharegpt4v,
  title     = {{ShareGPT4V}: Improving Large Multi-Modal Models with Better Captions},
  author    = {Chen, Lin and Li, Jinsong and Dong, Xiaoyi and Zhang, Pan and He, Conghui and Wang, Jiaqi and Zhao, Feng and Lin, Dahua},
  booktitle = {European Conference on Computer Vision},
  pages     = {370--387},
  year      = {2024},
  publisher = {Springer}
}

@inproceedings{yu2016modeling,
  title     = {Modeling Context in Referring Expressions},
  author    = {Yu, Licheng and Poirson, Patrick and Yang, Shan and
               Berg, Alexander C. and Berg, Tamara L.},
  booktitle = {Proceedings of the European Conference on Computer Vision},
  pages     = {69--85},
  year      = {2016},
  doi       = {10.1007/978-3-319-46475-6_5}
}

@inproceedings{zhang2025lmmseval,
  title     = {{LMMs-Eval}: Reality Check on the Evaluation of Large Multimodal Models},
  author    = {Zhang, Kaichen and Li, Bo and Zhang, Peiyuan and Pu, Fanyi and
               Cahyono, Joshua Adrian and Hu, Kairui and Liu, Shuai and
               Zhang, Yuanhan and Yang, Jingkang and Li, Chunyuan and Liu, Ziwei},
  booktitle = {Findings of the Association for Computational Linguistics: NAACL 2025},
  pages     = {881--916},
  year      = {2025},
  publisher = {Association for Computational Linguistics},
  doi       = {10.18653/v1/2025.findings-naacl.51}
}

@article{goyal2019making,
  title   = {Making the {V} in {VQA} Matter: Elevating the Role of Image Understanding in Visual Question Answering},
  author  = {Goyal, Yash and Khot, Tejas and Agrawal, Aishwarya and
             Summers-Stay, Douglas and Batra, Dhruv and Parikh, Devi},
  journal = {International Journal of Computer Vision},
  volume  = {127},
  number  = {4},
  pages   = {398--414},
  year    = {2019},
  doi     = {10.1007/s11263-018-1116-0}
}

@article{li2023seed,
  title         = {{SEED-Bench}: Benchmarking Multimodal {LLMs} with Generative Comprehension},
  author        = {Li, Bohao and Wang, Rui and Wang, Guangzhi and
                   Ge, Yuying and Ge, Yixiao and Shan, Ying},
  journal       = {arXiv preprint arXiv:2307.16125},
  year          = {2023},
  eprint        = {2307.16125},
  archivePrefix = {arXiv},
  primaryClass  = {cs.CV}
}

@article{liu2024ocrbench,
  title   = {{OCRBench}: On the Hidden Mystery of {OCR} in Large Multimodal Models},
  author  = {Liu, Yuliang and Li, Zhang and Huang, Mingxin and Yang, Biao and
             Yu, Wenwen and Li, Chunyuan and Yin, Xu-Cheng and
             Liu, Cheng-Lin and Jin, Lianwen and Bai, Xiang},
  journal = {Science China Information Sciences},
  volume  = {67},
  number  = {12},
  year    = {2024},
  doi     = {10.1007/s11432-024-4235-6}
}

@inproceedings{li2023evaluating,
  title     = {Evaluating Object Hallucination in Large Vision-Language Models},
  author    = {Li, Yifan and Du, Yifan and Zhou, Kun and Wang, Jinpeng and
               Zhao, Wayne Xin and Wen, Ji-Rong},
  booktitle = {Proceedings of the 2023 Conference on Empirical Methods in Natural Language Processing},
  pages     = {292--305},
  year      = {2023},
  publisher = {Association for Computational Linguistics},
  doi       = {10.18653/v1/2023.emnlp-main.20}
}

@inproceedings{lu2022learn,
  title     = {Learn to Explain: Multimodal Reasoning via Thought Chains for Science Question Answering},
  author    = {Lu, Pan and Mishra, Swaroop and Xia, Tony and Qiu, Liang and
               Chang, Kai-Wei and Zhu, Song-Chun and Tafjord, {\O}yvind and
               Clark, Peter and Kalyan, Ashwin},
  booktitle = {Advances in Neural Information Processing Systems},
  volume    = {35},
  year      = {2022}
}

@article{fu2026mme,
  title={Mme: A comprehensive evaluation benchmark for multimodal large language models},
  author={Fu, Chaoyou and Chen, Peixian and Shen, Yunhang and Qin, Yulei and Zhang, Mengdan and Lin, Xu and Yang, Jinrui and Zheng, Xiawu and Li, Ke and Sun, Xing and others},
  journal={Advances in Neural Information Processing Systems},
  volume={38},
  year={2026}
}

@article{zhu2025visionselector,
  title={VisionSelector: End-to-End Learnable Visual Token Compression for Efficient Multimodal LLMs},
  author={Zhu, Jiaying and Zhu, Yurui and Lu, Xin and Yan, Wenrui and Li, Dong and Liu, Kunlin and Fu, Xueyang and Zha, Zheng-Jun},
  journal={arXiv preprint arXiv:2510.16598},
  year={2025}
}

@article{zeng2026glimpse,
  title={A glimpse to compress: Dynamic visual token pruning for large vision-language models},
  author={Zeng, Quan-Sheng and Li, Yunheng and Wang, Qilong and Jiang, Peng-Tao and Wu, Zuxuan and Cheng, Ming-Ming and Hou, Qibin},
  journal={IEEE Transactions on Circuits and Systems for Video Technology},
  year={2026},
  publisher={IEEE}
}

@inproceedings{wang2026top,
  title={TOP-RL: Task-Optimized Progressive Token Pruning with Reinforcement Learning for Vision Language Models},
  author={Wang, Hengyi and Xie, Weiying and Jiang, Hui and Wei, Yaotao and Jiang, Kai and Cao, Mingxiang and Hao, Chenhe and Fang, Leyuan},
  booktitle={Proceedings of the AAAI Conference on Artificial Intelligence},
  volume={40},
  pages={15824--15832},
  year={2026}
}

@inproceedings{ji2026vispco,
 title={{VisPCO}: Visual Token Pruning Configuration Optimization via Budget-Aware {Pareto}-Frontier Learning for Vision-Language Models},
 author={Ji, Huawei and Sun, Yuanhao and Jin, Yuan and Deng, Cheng and Ding, Jiaxin and Fu, Luoyi and Wang, Xinbing},
 booktitle={Proceedings of the 64th Annual Meeting of the Association for Computational Linguistics (Volume 1: Long Papers)},
 pages={9281--9301}, year={2026}
}

@inproceedings{ji2025aceparse,
 title={{AceParse}: A Comprehensive Dataset with Diverse Structured Texts for Academic Literature Parsing},
 author={Ji, Huawei and Deng, Cheng and Xue, Bo and Jin, Zhouyang and Ding, Jiaxin and Gan, Xiaoying and Fu, Luoyi and Wang, Xinbing and Zhou, Chenghu},
 booktitle={ICASSP 2025-2025 IEEE International Conference on Acoustics, Speech and Signal Processing (ICASSP)},
 pages={1--5}, year={2025}, organization={IEEE}
}

@inproceedings{sun2026hap,
 title={{HAP}: Head-Adaptive Visual Token Pruning via Cross-Modal Alignment},
 author={Sun, Yuanhao and Ji, Huawei and Jin, Yuan and Deng, Cheng and Fu, Luoyi and Wang, Xinbing},
 booktitle={Findings of the Association for Computational Linguistics: EMNLP 2026},
 pages={30893--30911}, year={2026}
}

\end{document}